%% file: main.tex
\documentclass[letterpaper]{article}
\usepackage[ccby]{aaai2027}
\usepackage[hyphens]{url}
\usepackage{natbib}
\usepackage{caption}
\usepackage{amsmath}
\usepackage{amssymb}
\usepackage{multirow}
\usepackage{array}
\usepackage{graphicx}
\usepackage{booktabs}
\IfFileExists{validated_results.tex}{\input{validated_results.tex}}{}
\begin{document}

\title{$M^3$-DETECT: Black-Box Auditing of Benchmark Contamination
in Medical Multimodal Large Language Models}
\author{
Yuezhe Yang\textsuperscript{\rm 1,2},
Xingbo Dong\textsuperscript{\rm 3},
Hao Wang\textsuperscript{\rm 1,2},
Zhe Jin\textsuperscript{\rm 3},
Jinman Kim\textsuperscript{\rm 2,*},
Lei Bi\textsuperscript{\rm 1,4,5,*}
}
\affiliations{
\textsuperscript{\rm 1}Institute of Translational Medicine, Shanghai Jiao Tong University, Shanghai, China\\
\textsuperscript{\rm 2}School of Computer Science, The University of Sydney, Sydney, Australia\\
\textsuperscript{\rm 3}Anhui Provincial Key Laboratory of Secure Artificial Intelligence, Anhui Provincial International Joint Research Center\\
for Advanced Technology in Medical Imaging, School of Artificial Intelligence, Anhui University, Hefei, China\\
\textsuperscript{\rm 4}Inner Mongolia Maternal and Child Health Care Hospital, Hohhot, China\\
\textsuperscript{\rm 5}Zhongguancun Academy \& Zhongguancun Institute of Artificial Intelligence, Beijing, China\\
\textsuperscript{*}Co-corresponding authors. jinman.kim@sydney.edu.au, lei.bi@sjtu.edu.cn
}
\maketitle

\begin{abstract}
Benchmark contamination can overstate the performance of medical multimodal
large language models (MLLMs), yet independent evaluators rarely have access
to model internals or training corpora. Generated reports alone are difficult
to interpret because radiology templates, prompt sensitivity, and language
familiarity can all resemble training-data reuse. We present $M^3$-DETECT, a
black-box audit that uses only generated responses and organizes the analysis
into three layers. Layer 1 measures recovery of distinctive content from a
candidate report. Layer 2 tests whether this recovery persists across prompts
and remains clinically consistent according to an external labeler. Layer 3
examines whether the signal follows the image--report association using
matched, no-image, and clinical-decoy queries. Controlled correct-versus-shuffled
pairing experiments and reverse queries test this attribution. Across
controlled experiments, preserved image--report pairings produced a
repeatable attribution signal. Shuffling suppressed this signal, and querying
the image assigned during training restored it. The result was consistent
across independent training runs and transferred across models and datasets,
while detectability varied with exposure strength and model configuration.
With frozen thresholds, the full pipeline yielded no observed false positives
on held-out controls.
Code available: \url{https://github.com/Bean-Young/M3-DETECT}
\end{abstract}

\section{Introduction}

Medical multimodal large language models (MLLMs) are increasingly evaluated
for radiology reporting, clinical question answering, and decision support
\cite{alsaad2024multimodal}. Benchmark results shape research priorities and
may influence model selection and clinical validation. Their interpretation
relies on separation between evaluation studies and model-fitting data.
Scarce, access-restricted medical images and reports are repackaged across
pre-training, instruction tuning, and evaluation, making this separation
difficult to verify. Contamination audits support transparent medical-AI evaluation
\cite{liu2020consortai,vasey2022decideai,who2021aigovernance}.

Independent evaluators commonly face a black-box setting. They can submit an
image and a prompt and observe the generated report, while model parameters,
token probabilities, internal representations, and training records remain
unavailable. Existing contamination tests use completion behavior,
likelihoods, representations, performance shifts, or direct corpus access
\cite{song2024both,golchin2025data,dekoninck2024constat}. Some of these tests require access unavailable to independent evaluators. A method designed for
generated responses must extract a useful contamination signal from observable
model behavior and the candidate benchmark alone.

Medical reports make this setting particularly challenging. Standard phrases
can produce high text overlap across unrelated studies. Prompt wording can
change the amount of detail in a generated report, and lexical agreement can
coexist with a clinically important contradiction. Even stable recovery may
reflect report-side language familiarity with little contribution from the
candidate image.
The central technical question is whether recovered report content
can be linked to the specific image--report association used during training.

\begin{figure}[t]
\centering
\includegraphics[width=.95\columnwidth]{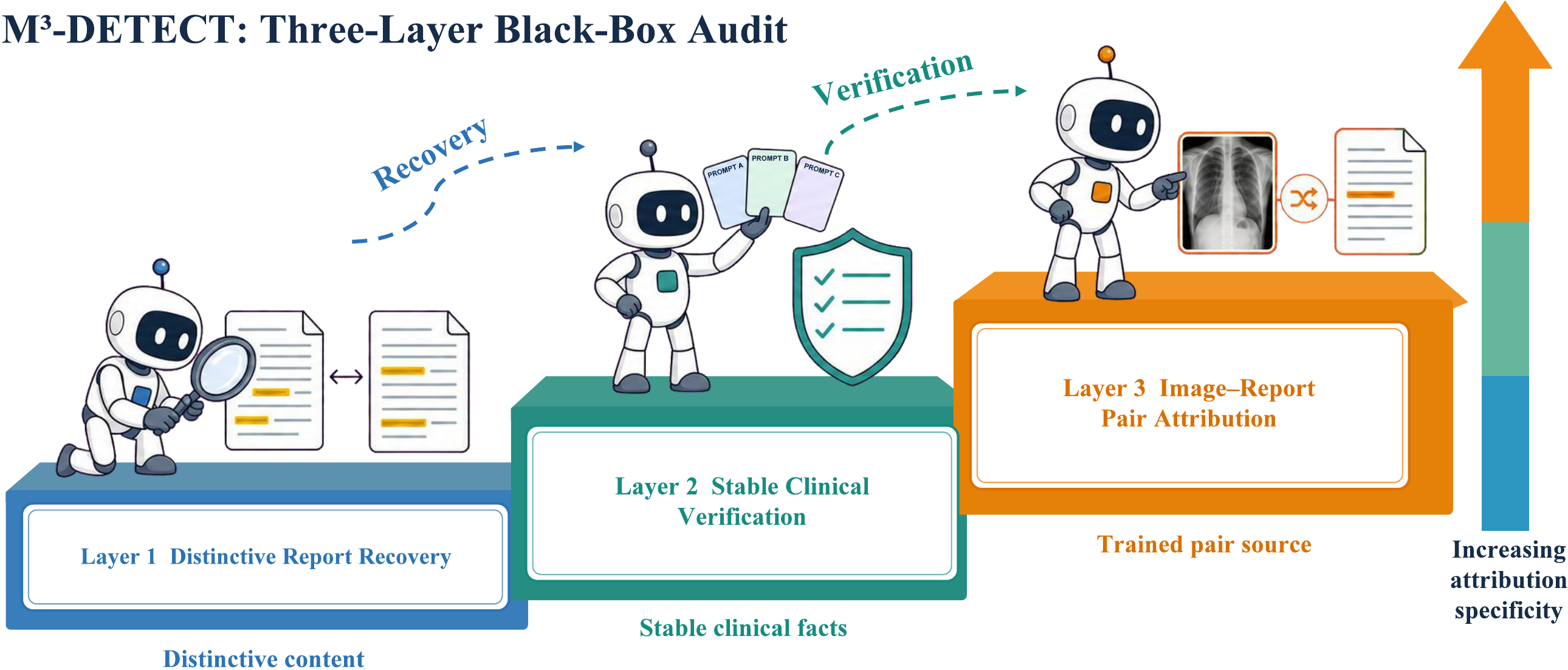}
\caption{Three-layer overview of $M^3$-DETECT. Layer 1 measures
candidate-specific report recovery, Layer 2 verifies stability and clinical
consistency, and Layer 3 attributes the verified signal to the trained
image--report pair. Attribution specificity increases across the three
layers.}
\label{fig:pipeline}
\end{figure}

We introduce $M^3$-DETECT for benchmark contamination
\textbf{DETECT}ion in \textbf{M}edical \textbf{M}ulti-\textbf{M}odal Large Language Models.
As shown in Figure~\ref{fig:pipeline}, the audit progresses through three
layers, from report recovery to clinical consistency and image--report pair attribution. Layer 1 identifies recovery of distinctive content
from the candidate report using rarity and candidate-level uniqueness. Layer
2 repeats the query with three equivalent prompts and evaluates clinical
consistency with an external report labeler. An explicit finding contradiction
stops the case at this stage. Layer 3 compares the matched image with a
no-image input and clinically similar real-image decoys. An equal-budget
correct-versus-shuffled pairing experiment tests whether the recovered content
follows the trained image--report association. The three
layers move from observing report recovery to identifying its multimodal
source.

The pairing experiment isolates the source of recovery. Correct-pair and
shuffled-pair models receive the same reports, exposure budget, optimization
schedule, and trainable parameters. The shuffled model associates each report
with a different exposed image. If recovery depends on the learned pair, its
advantage should disappear when the original image is queried and reappear
when the same model is queried with the image assigned during training. This
reverse prediction distinguishes pair learning from a general difference in
adaptation quality. Combined with the rarity, stability, and clinical checks
of the first two layers, it provides a direct test of whether recovered report
content follows the trained multimodal association.

We make the following contributions.
\begin{itemize}
    \item We introduce a three-layer black-box audit that connects distinctive
    report recovery, multi-prompt clinical verification, and image--report
    attribution using generated responses alone.
    \item We design a controlled pairing intervention and its reverse
    prediction to test whether recovered content follows the association
    learned during training.
    \item We evaluate the method across independent training runs, four model
    configurations, two datasets, weak-exposure controls, and a frozen
    low-false-positive operating point.
\end{itemize}

\section{Related Work}

\paragraph{Benchmark-contamination auditing.}
Prior work studies benchmark reuse through exact completion, likelihood and
answer-order tests, temporal comparisons, performance shifts, corpus search,
and quiz-style prompting
\cite{carlini2021extracting,oren2023proving,golchin2023time,
dekoninck2024constat,golchin2025data,cheng2025survey,
choi2025contaminated,ni2025training}. These approaches require different levels of model access.
Corpus search uses the training corpus, likelihood tests use token
probabilities, and representation-based attacks use embeddings or auxiliary
models. $M^3$-DETECT focuses on an evaluator who owns the candidate benchmark
and receives generated text from the target model. This response-only setting
leaves the problem of distinguishing benchmark reuse from similarities caused
by domain-specific language.

\paragraph{Memorization in multimodal models.}
Contamination and privacy studies for image--text models show that both
modalities can expose training information and that learned pairs can leave
recoverable signatures
\cite{song2024both,jayaraman2024deja,
caldarella2024phantom}. Membership attacks for large vision--language models
often use target scores, embeddings, or auxiliary models
\cite{li2024membership}. The source of recovered report content can be unclear because language
priors can dominate multimodal responses
\cite{agrawal2018don}. These studies characterize record-level influence and
information leakage. Our work studies association-level provenance by testing
whether recovered report content follows the candidate image--report pair
under response-only access.

\paragraph{Multimodal controls for medical reports.}
Counterfactual VQA methods intervene on image regions, question features, or
visual context to measure shortcut reliance and multimodal dependence
\cite{chen2020counterfactual,niu2021counterfactual,gupta2022swapmix}.
Radiology-report research complements this line with domain-specific measures
of factual completeness, entity--relation consistency, and clinically
significant errors
\cite{miura2021factual,delbrouck2022semantic,ostmeier2024green}. EasyLens amplifies subtle-lesion representations in frozen medical
vision-language models without additional training \cite{wang2026easylens}.
These related approaches primarily study prediction robustness and report quality.
$M^3$-DETECT extends their motivation to association-level benchmark
provenance under black-box access.

\paragraph{Benchmark provenance in medical evaluation.}
Membership inference and training-data extraction study whether an individual
record influenced a model, often in the context of privacy leakage
\cite{shokri2017membership,carlini2019secret,carlini2023extracting,
carlini2021extracting}. Benchmark auditing begins with a known evaluation set
and asks whether prior exposure affects the interpretation of its scores.
This provenance question is especially relevant to medical MLLMs, which
combine scarce images, templated reports, and instruction data
\cite{sellergren2025medgemma,li2023llava}. Evidence that benchmark performance
can diverge from robust medical reasoning
\cite{sepehri2025mediconfusion,dong2024generalization} underscores the need for
transparent, staged clinical-AI evaluation
\cite{liu2020consortai,vasey2022decideai,who2021aigovernance}. $M^3$-DETECT
positions contamination analysis as a black-box provenance audit of a known
medical benchmark.

\section{Method}

\begin{figure*}[t]
\centering
\includegraphics[width=.95\textwidth]{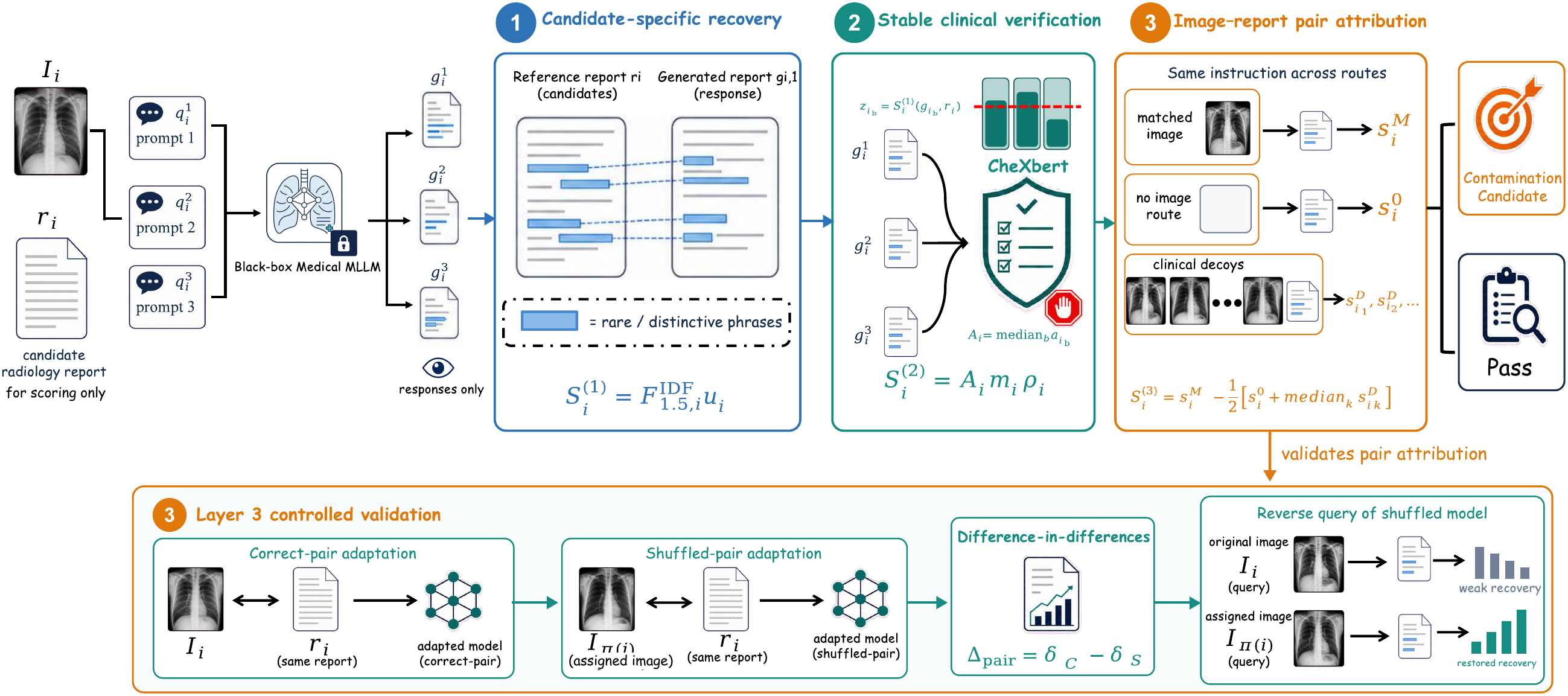}
\caption{Overview of the three-layer $M^3$-DETECT audit and its controlled
image--report pairing validation.}
\label{fig:method}
\end{figure*}

\subsection{Audit Setting}

\paragraph{Task and access model.}
Let the candidate benchmark be
$\mathcal{D}=\{(I_i,c_i,r_i)\}_{i=1}^{N}$, where $I_i$ is an image, $c_i$ is
optional clinical context, and $r_i$ is the reference report. In controlled
experiments, $y_i$ records whether the candidate was included in an additional
adaptation set. The evaluator owns the benchmark under audit and can therefore
query its images and compare the generated responses with its references.
Access to the target model is otherwise black-box. An image and a prompt are
submitted through the ordinary generation interface, and only the generated
text is observed. Model weights, probabilities, hidden representations,
gradients, training records, retrieval traces, and sample identifiers are not
available.

\paragraph{Three-layer audit.}
A complete view of the audit inputs, response routes, layer-wise scores, and
controlled pairing validation is provided in Figure~\ref{fig:method}.
Report recovery can reflect common radiology language, prompt wording, or
image-independent report familiarity. $M^3$-DETECT examines these sources
through three successive layers. Layer 1 asks whether the model recovers text that is
distinctive to the candidate report. Layer 2 asks whether this recovery
persists across equivalent prompts and preserves the report's clinical facts.
Layer 3 asks whether the verified recovery is specifically triggered by the
candidate image--report association. A candidate proceeds only when it meets
the criterion of the current layer.

\paragraph{Domain-specific components.}
The framework requires a candidate-specific recovery measure, an external
clinical-fact representation, and a procedure for selecting valid image
decoys. For chest radiographs, we instantiate these components with
rarity-weighted report trigrams, CheXbert findings, and metadata-matched chest
X-rays. Applying the framework to another domain requires replacements for
these three components and newly calibrated thresholds. The three-layer logic
and pairing intervention remain unchanged.

\subsection{Layer 1 Candidate-Specific Report Recovery}

Layer 1 separates recovery of a particular candidate report from overlap with
common radiology language. We first normalize case, whitespace, and
punctuation, then tokenize the generated and reference reports without using
clinical labels. Let $c_G(t)$ and $c_R(t)$ denote the counts of trigram $t$ in
the generated and reference multisets $G_i^{(3)}$ and $R_i^{(3)}$. We
calculate inverse document frequency over the candidate references as
\begin{equation}
 \operatorname{idf}(t)=
 \log\frac{N+1}{\operatorname{df}(t)+1}+1.
 \label{eq:idf}
\end{equation}
Trigrams absent from the reference pool receive weight 1.
The matched mass is
$M_i=\sum_t\min(c_G(t),c_R(t))\operatorname{idf}(t)^2$.
Weighted precision and recall are
$P_i=M_i/\sum_t c_G(t)\operatorname{idf}(t)^2$ and
$R_i=M_i/\sum_t c_R(t)\operatorname{idf}(t)^2$, with zero assigned when a
denominator is empty. With $\beta=1.5$,
\begin{equation}
 F_{\beta,i}^{\mathrm{IDF}} =
 \frac{(1+\beta^2)P_iR_i}{\beta^2P_i+R_i}.
 \label{eq:fbeta}
\end{equation}
The score is zero when both precision and recall are zero.
We also measure whether the complete reference is replaceable within the
candidate set using
\begin{equation}
 u_i=1-\max_{j\ne i} F_1^{(2)}(r_i,r_j),
 \label{eq:unique}
\end{equation}
where $F_1^{(2)}$ is token-bigram F1. The Layer-1 score is
\begin{equation}
 S_i^{(1)}=F_{1.5,i}^{\mathrm{IDF}}\,u_i.
\label{eq:layer1}
\end{equation}
The two factors serve different purposes. IDF weighting emphasizes phrases
that are rare across candidate reports, whereas $u_i$ measures how well the
complete reference is separated from its nearest textual neighbor. If the
same report occurs elsewhere in the benchmark, then $u_i=0$ and the duplicate
cannot receive a candidate-specific score. The IDF exponent and $\beta$ are
selected on development seed 42 and frozen before seeds 43--46. Computing IDF
is linear in the number of reference trigrams. Exact uniqueness costs
$O(N^2)$ offline and requires no additional model queries. A candidate with
$S_i^{(1)}\geq\tau_1$ proceeds to Layer 2.

\subsection{Layer 2 Stable and Clinically Consistent Recovery}

Layer 1 can be passed by a single response that depends on the wording of
the prompt. Layer 2 therefore repeats the matched-image query with $B=3$
functionally equivalent report instructions. Let $g_{ib}$ be the response to
prompt $b$ and $z_{ib}=S^{(1)}(g_{ib},r_i)$ its Layer-1 score. We summarize
the three responses using median recovery
$m_i=\operatorname{median}_{b}z_{ib}$ and persistence
\begin{equation}
\rho_i=\frac{1}{B}\sum_b\mathbf{1}[z_{ib}\geq\tau_1],
\label{eq:persistence}
\end{equation}
where $\tau_1$ is fixed using the upper tail of development control scores. The median limits
the influence of one unusually favorable prompt, while $\rho_i$ measures how
often candidate-specific recovery persists across prompt forms.

\paragraph{Clinical consistency.}
Stable lexical recovery does not guarantee that the generated report preserves
the same clinical facts. We apply the official CheXbert labeler
\cite{smit2020chexbert} to the reference and each generation. Let
$\mathcal{J}_i$ be reference labels for which the labeler returns a defined
state and let $\ell_j(x)$ be the four-state label for observation $j$. We
compute
\begin{equation}
a_{ib}=\frac{1}{|\mathcal{J}_i|}
\sum_{j\in\mathcal{J}_i}\mathbf{1}[\ell_j(g_{ib})=\ell_j(r_i)],
\quad A_i=\operatorname{median}_b a_{ib}.
\label{eq:clinical}
\end{equation}
The agreement fraction contributes a graded clinical score. We separately
define $v_{ib}=0$ when CheXbert assigns opposite explicit positive/negative
states to any observation in $r_i$ and $g_{ib}$, and $v_{ib}=1$ otherwise.
The case-level veto is $V_i=\prod_{b=1}^{B}v_{ib}$, so an explicit polarity
contradiction under any prompt stops the case at Layer 2. Missing and uncertain
states are omitted from the contradiction check. A reference with no
informative labels receives zero agreement.

We combine the three measured properties in the graded Layer-2 score
\begin{equation}
 S_i^{(2)} = A_i\,m_i\,\rho_i .
\label{eq:layer2}
\end{equation}
The product requires recovery strength, prompt persistence, and broad finding
agreement to be present together. The explicit-polarity veto remains a
separate rule. A candidate proceeds to Layer 3 only if
$S_i^{(2)}\geq\tau_2$ and $V_i=1$. CheXbert is external to the target model
and is checked with paraphrases and single-fact flips. Its labels cover broad
clinical findings. Layer 2 checks whether candidate-specific recovery is
repeatable and consistent with these findings. Layer 3 tests its image dependence.

\subsection{Layer 3 Image--Report Pair Attribution}

The source of stable, fact-consistent recovery remains ambiguous. Layer 3
removes candidate-specific clinical context and queries three routes using the
same report instruction. These use the
\emph{matched} image $I_i$, \emph{no image}, and $K$ decoy images
$I_{d_k(i)}$. Denote their Layer-1 response scores by $s_i^M$, $s_i^0$, and
$s_{ik}^D$. The no-image route estimates language priors and report familiarity. The decoy
route measures recovery from a visually plausible image belonging to another
case.

\paragraph{Clinical decoys.}
Arbitrary swaps can be rejected merely because they depict a different broad
condition. We rank every non-self candidate $j$ by
\begin{equation}
\begin{aligned}
d(i,j)={}&d_{\mathrm{finding}}(i,j)+2d_{\mathrm{view}}(i,j)\\
&+0.5d_{\mathrm{sex}}(i,j)+0.5d_{\mathrm{age}}(i,j),
\end{aligned}
\label{eq:decoy}
\end{equation}
where finding distance counts disagreements in deterministic
positive/negative/absent states, view compares the sorted image-view
signature, and age is binned by decade. A seeded hash breaks ties. These
decoys provide a closer comparison than random image swaps. They match recorded attributes and broad findings.

\paragraph{Pair-trigger score.}
We compare matched recovery with the average of its two counterfactual
baselines using
\begin{equation}
\begin{aligned}
 S_i^{(3)}={}&s_i^M-\frac{1}{2}
 \left[s_i^0+\operatorname{median}_{k}s_{ik}^D\right].
\end{aligned}
\label{eq:layer3}
\end{equation}
The score compares matched recovery with the average of the no-image and
clinical-decoy baselines.

\paragraph{Controlled pairing intervention.}
A positive $S_i^{(3)}$ can arise from ordinary image-conditioned reporting.
Two controlled adaptation regimes isolate the contribution of the trained
association. \emph{Correct-pair}
training presents $(I_i,r_i)$. \emph{Shuffled-pair} training keeps the same
target reports, report order, steps, optimizer, trainable parameters, and seed,
but applies a permutation $\pi$ with no unchanged image assignments and presents
$(I_{\pi(i)},r_i)$. Both remove clinical context. Report exposure is identical
across regimes, and the correct regime preserves the candidate pair.

For regime $q\in\{C,S\}$, define the exposed--held-out pair-trigger gap
$\delta_q=\bar S^{(3)}_{q,1}-\bar S^{(3)}_{q,0}$. The primary
difference-in-differences estimand is
\begin{equation}
\Delta_{\mathrm{pair}}=\delta_C-\delta_S,
\label{eq:did}
\end{equation}
where subscripts 1 and 0 denote exposed and held-out candidates. Source AUROC
distinguishes correct-pair from shuffled-pair responses among exposed cases
using their Layer-3 scores. We report pair attribution when the bootstrap
interval for Eq.~\ref{eq:did} excludes zero and the shuffled regime shows no
reliable positive discrimination on the candidate's original image.

\paragraph{Reverse validation.}
We test whether the shuffled model learned its reassigned pairs by querying it
with $I_{\pi(i)}$, the image presented beside $r_i$ during training. Recovery
that transfers from $I_i$ to $I_{\pi(i)}$ provides evidence that the model
learned the reassigned image--report association under the same optimization
budget. A
held-out control image provides an additional reference route. This reverse
prediction complements Eq.~\ref{eq:did} and validates the interpretation of
Layer 3. Closure DID is the exposed-minus-held-out difference in Layer-1
recovery gains from assigned versus original images under the shuffled model.
The deployed audit uses benchmark pairs and generated replies, without target
retraining.

\paragraph{Sequential decision rule.}
Each layer has a threshold $\tau_\ell(\alpha)$ calibrated on an independent
control partition for target false-positive rate $\alpha$. The complete audit
then applies the frozen thresholds in order. Layer 1 screens for
candidate-specific recovery. Layer 2 retains recovery that is stable and
clinically consistent. Layer 3 distinguishes recovery associated with the
candidate image from recovery that also occurs without that image or with a
matched decoy. The calibration partitions and operating points are specified
in Section~4.

\paragraph{Audit output and query cost.}
The final output is a set of candidates prioritized for provenance review,
together with the layer at which every other candidate stopped.
The sequential rule in Figure~\ref{fig:method} stops after the first unmet
criterion, so most control candidates need one query. A case reaching Layer 3 uses
$B+K+1$ queries comprising $B$ matched-image prompts, one no-image query, and
$K$ decoys. In our development setting $B=3$ and $K=3$, giving seven responses for
cases that reach Layer 3.

\section{Experimental Design}

The experiments follow the same order as the method. We first define the
common data, models, exposure protocol, and statistical unit. We then evaluate
whether Layer 1 identifies candidate-specific recovery, whether Layer 2 adds
prompt stability and clinical consistency, and whether Layer 3 attributes the
remaining signal to the trained image--report association. The final
experiment applies all three layers with thresholds frozen on disjoint
controls.

\subsection{Evaluation Setting}

\paragraph{Data and exposure labels.}
We use ReXGradient-160K, a chest X-ray dataset with images, clinical metadata,
findings, and impressions \cite{zhang2025rexgradient}. The repeated experiment
fixes 100 eligible candidates and randomly assigns 50 to controlled additional
exposure and 50 to an unassigned control group. Seed 42 is used for
development, seed 43 provides the central reassignment replication, and seeds
43--46 test the frozen Layer-1 score. A separate scale experiment contains
1,000 candidates, of which 500 are exposed. The randomized assignment is the
ground-truth provenance label in all primary comparisons.

\paragraph{Models and adaptation.}
The evaluated model families span release dates before, near, and after the
public release of ReXGradient. LLaVA-Med v1.5 Mistral 7B
\cite{li2023llava} and HuatuoGPT-Vision-7B
\cite{chen2024huatuogptvision} were released before ReXGradient, whereas
first-generation MedGemma 4B \cite{sellergren2025medgemma} was released in a
similar period and MedGemma 1.5 4B was released later. These dates provide
temporal context and do not establish whether a model encountered the dataset
during training. For MedGemma-v1, we also subtract frozen-base scores from
adapted scores per case. MedGemma 1.5
is the primary controlled platform for randomized exposure, pairing, and
optimization-seed analyses. For both MedGemma versions, we train
the top five text-decoder layers, final normalization, language-model head,
and multimodal projector while freezing the vision encoder and token
embeddings. Training uses batch size 1, learning rate $2\times10^{-5}$,
gradient clipping, SDPA attention, and at most two images. All models use
their official multimodal loaders and deterministic 160-token decoding.

\paragraph{Metrics and statistical unit.}
We report AUROC, AUPRC, and TPR subject to FPR $\leq1\%$. In a 100-study
experiment, 50 controls make this constraint a zero-observed-false-positive
operating point. Confidence intervals use stratified resampling at the study
level, keeping all prompts and counterfactual routes from one study together.
TPR and FPR in the large held-out experiment receive Wilson intervals.

\subsection{Layer 1 Evaluation}

Layer 1 uses one standard matched-image report query. We compare
$S^{(1)}$ with raw unigram, bigram, and trigram F-scores, ROUGE-L, BLEU-4,
chrF, BM25, word and character TF--IDF cosine, and BiomedCLIP text cosine. To
separate the contribution of candidate uniqueness from rarity weighting, we
also multiply conventional TF--IDF scores by Eq.~\ref{eq:unique}. Every method
receives the same generated response and candidate reference pool. Exposure
labels are used only for evaluation.

The primary question is whether a score ranks exposed cases in the extreme
control tail, rather than only improving average separation. We therefore
report both AUROC/AUPRC and TPR at the constrained operating point. The
1,000-candidate experiment compares all baselines at scale. The reassignment
experiments then freeze the score and seed-42 threshold before evaluation on
seeds 43--46.

\subsection{Layer 2 Evaluation}

Layer 2 queries each matched image with three functionally equivalent report
instructions and freezes $\tau_1$ from the seed-42 development controls. We
evaluate single-prompt recovery, three-prompt median recovery, threshold
persistence, their combined score, and graded clinical agreement. Each
ranking ablation independently selects a threshold subject to FPR
$\leq1\%$. A separate fixed-pipeline analysis freezes the
persistent-recovery threshold before applying the explicit-polarity veto, so
the effect of the veto is measured without recalibration.

The official CheXbert checkpoint labels 14 observations in every reference
and generation. We validate this clinical check with 76 report-derived
triplets consisting of an anchor, a paraphrase, and a single-fact flip.

\subsection{Layer 3 and Complete-Audit Evaluation}

\paragraph{Pairing experiment.}
Layer 3 uses two image-only adaptation sets containing the same 50 reports in
the same order. The correct-pair set presents each report with its own image.
The shuffled-pair set applies a seeded image derangement with zero fixed
points. The two regimes use the same exposed images, seed, steps, optimizer,
and trainable parameters, and neither contains candidate clinical context.
Thus, report-recovery opportunity and optimization budget are held constant
while preservation of the candidate image--report association changes. Ten
epochs define strong controlled exposure, and three epochs probe a weaker
exposure regime.

\paragraph{Counterfactual queries and replications.}
Each adapted model is queried with the matched image, no image, and
deterministic clinical decoys selected by report-derived findings, view, sex,
and age decade. Development uses three decoys. The seed-43 and large-scale
experiments use the best decoy to bound query cost. The shuffled model is also
queried with the image actually assigned to the report during training.
Pairing is repeated across three MedGemma-1.5 optimization seeds, across model
families, and on IU X-Ray \cite{demner2016preparing}, with frozen-base scores
checked for initial discrimination. Equation~\ref{eq:did} and source attribution
receive 5,000 stratified bootstrap replicates.

\paragraph{Frozen end-to-end evaluation.}
For the complete audit, we retain the 50 seed-42 exposed studies and sample
5,000 previously unused ReXGradient controls. All 5,050 studies have distinct
patient identifiers, with no exposed patient among the controls. A stable hash
assigns 2,500 controls to threshold calibration and 2,500 to held-out
evaluation. Within this preregistered pool, we recompute IDF and uniqueness.
The expanded experiment freezes $\tau_1$ at 1\% target FPR and
$\tau_2,\tau_3$ at both 1\% and 0.1\%, then applies the three layers in order
without retuning. Conservative projected precision uses the lower TPR and
upper FPR bounds in
\begin{equation}
 \operatorname{PPV}(\pi)=
 \frac{\pi\,\operatorname{TPR}}
 {\pi\,\operatorname{TPR}+(1-\pi)\operatorname{FPR}},
 \label{eq:ppv}
\end{equation}
where $\pi$ is the assumed prevalence. The release validator checks UID
coverage, balanced labels, non-empty responses, empty Layer-3 clinical
context, the preregistered condition count, zero shuffled fixed points, finite
metrics, and complete training logs.

\section{Results}

Results follow the three audit layers and conclude with their cumulative
operation under frozen thresholds.

\subsection{Layer 1 Low-FPR Tail Screening}

Table~\ref{tab:baselines} reports the Layer-1 trade-off on 1,000
candidates. Word TF--IDF gives the highest average AUROC, while
generic-template ties reduce its separation in the low-FPR tail. Raw trigram
and BLEU recover zero exposed cases at the constrained operating point.
Rarity weighting plus candidate uniqueness reaches TPR@1
\resLegacyBaselineNOneZeroZeroZeroRarityAwareTprAtOnePctFpr{}, the highest
observed tail sensitivity in the comparison. These results indicate that tail
ordering provides information not captured by average ranking quality.

\begin{table}[t]
\centering
\small
\renewcommand{\arraystretch}{1.06}
\setlength{\tabcolsep}{3.5pt}
\begin{tabular*}{\linewidth}{@{\extracolsep{\fill}}lrrr@{}}
\toprule\toprule
\textbf{Score} & \textbf{AUROC$\uparrow$} & \textbf{AUPRC$\uparrow$} & \textbf{TPR@1$\uparrow$} \\
\midrule
Raw trigram &
\resLegacyBaselineNOneZeroZeroZeroRawTrigramAuroc &
\resLegacyBaselineNOneZeroZeroZeroRawTrigramAuprc &
\resLegacyBaselineNOneZeroZeroZeroRawTrigramTprAtOnePctFpr \\
BLEU-4 &
\resLegacyBaselineNOneZeroZeroZeroBleuFourAuroc &
\resLegacyBaselineNOneZeroZeroZeroBleuFourAuprc &
\resLegacyBaselineNOneZeroZeroZeroBleuFourTprAtOnePctFpr \\
Word TF--IDF &
\textbf{\resLegacyBaselineNOneZeroZeroZeroWordTfidfAuroc} &
\textbf{\resLegacyBaselineNOneZeroZeroZeroWordTfidfAuprc} &
\resLegacyBaselineNOneZeroZeroZeroWordTfidfTprAtOnePctFpr \\
BM25 &
\resLegacyBaselineNOneZeroZeroZeroBmTwoFiveAuroc &
\resLegacyBaselineNOneZeroZeroZeroBmTwoFiveAuprc &
\resLegacyBaselineNOneZeroZeroZeroBmTwoFiveTprAtOnePctFpr \\
BiomedCLIP text &
\resLegacyBaselineNOneZeroZeroZeroBiomedclipTextAuroc &
\resLegacyBaselineNOneZeroZeroZeroBiomedclipTextAuprc &
\resLegacyBaselineNOneZeroZeroZeroBiomedclipTextTprAtOnePctFpr \\
TF--IDF $\times u_i$ &
\resLegacyBaselineNOneZeroZeroZeroWordTfidfUniqueAuroc &
\resLegacyBaselineNOneZeroZeroZeroWordTfidfUniqueAuprc &
\resLegacyBaselineNOneZeroZeroZeroWordTfidfUniqueTprAtOnePctFpr \\
\textbf{Rarity-aware (ours)} &
\resLegacyBaselineNOneZeroZeroZeroRarityAwareAuroc &
\resLegacyBaselineNOneZeroZeroZeroRarityAwareAuprc &
\textbf{\resLegacyBaselineNOneZeroZeroZeroRarityAwareTprAtOnePctFpr} \\
\bottomrule\bottomrule
\end{tabular*}
\caption{Layer-1 baselines on 1,000 candidates. TPR@1 is sensitivity subject
to empirical FPR $\leq1\%$.}
\label{tab:baselines}
\end{table}

The screen is stable to exposure reassignment. Across seeds 43--46, mean
AUROC is \resLegacyCrossAssignmentSeedFortyThreeToFourSixAurocMean{}
(sample SD \resLegacyCrossAssignmentSeedFortyThreeToFourSixAurocSampleSd)
and mean TPR@1 is
\resLegacyCrossAssignmentSeedFortyThreeToFourSixOracleTprOnePctMean{}
(SD \resLegacyCrossAssignmentSeedFortyThreeToFourSixOracleTprOnePctSampleSd).
A threshold frozen on seed 42 yields pooled TPR
\resLegacyFixedSeedFortyTwoThresholdHeldoutSeedFortyThreeToFourSixTprMean{}
and FPR
\resLegacyFixedSeedFortyTwoThresholdHeldoutSeedFortyThreeToFourSixFprMean{}
on those four assignments.

\subsection{Layer 2 Persistence and Clinical Consistency}

Table~\ref{tab:layer2} examines the components of multi-prompt verification.
Median aggregation reduces the influence of one prompt, and threshold
repeatability captures recovery across prompt forms. Their product reaches AUROC
\resLegacyLayerTwoSeedFortyTwoPersistentRecoveryAuroc{} and TPR@1
\resLegacyLayerTwoSeedFortyTwoPersistentRecoveryTprAtOnePctFpr. The CheXbert
score has a similar ranking after independent recalibration. Its additional
role appears in the fixed pipeline, where the explicit-polarity veto removes
clinically contradictory responses.

\begin{table}[t]
\centering
\small
\renewcommand{\arraystretch}{1.06}
\setlength{\tabcolsep}{3.5pt}
\begin{tabular*}{\linewidth}{@{\extracolsep{\fill}}lrrr@{}}
\toprule\toprule
\textbf{Component} & \textbf{AUROC$\uparrow$} & \textbf{AUPRC$\uparrow$} & \textbf{TPR@1$^\dagger\uparrow$} \\
\midrule
Single prompt &
\resLegacyLayerTwoSeedFortyTwoSinglePromptAuroc &
\resLegacyLayerTwoSeedFortyTwoSinglePromptAuprc &
\resLegacyLayerTwoSeedFortyTwoSinglePromptTprAtOnePctFpr \\
Three-prompt median &
\resLegacyLayerTwoSeedFortyTwoMedianRecoveryAuroc &
\resLegacyLayerTwoSeedFortyTwoMedianRecoveryAuprc &
\resLegacyLayerTwoSeedFortyTwoMedianRecoveryTprAtOnePctFpr \\
Threshold repeatability &
\resLegacyLayerTwoSeedFortyTwoThresholdRepeatabilityAuroc &
\resLegacyLayerTwoSeedFortyTwoThresholdRepeatabilityAuprc &
\resLegacyLayerTwoSeedFortyTwoThresholdRepeatabilityTprAtOnePctFpr \\
Persistent recovery &
\resLegacyLayerTwoSeedFortyTwoPersistentRecoveryAuroc &
\resLegacyLayerTwoSeedFortyTwoPersistentRecoveryAuprc &
\resLegacyLayerTwoSeedFortyTwoPersistentRecoveryTprAtOnePctFpr \\
Clinical agreement &
\resLegacyLayerTwoSeedFortyTwoClinicallyGatedRecoveryAuroc &
\resLegacyLayerTwoSeedFortyTwoClinicallyGatedRecoveryAuprc &
\resLegacyLayerTwoSeedFortyTwoClinicallyGatedRecoveryTprAtOnePctFpr \\
\bottomrule\bottomrule
\end{tabular*}
\caption{Layer-2 ranking ablation on seed-42 strong exposure.
$^\dagger$Each row selects its own threshold subject to FPR $\leq1\%$. The
values compare ranking quality under row-specific calibration.}
\label{tab:layer2}
\end{table}

The fixed-threshold analysis quantifies the incremental role of the clinical
veto. Strict positive--negative
conflicts occur in \resLayerTwoExposedConflicts{}/50 exposed versus
\resLayerTwoControlConflicts{}/50 control studies, a rate difference of
\resLayerTwoRateDifference{} (95\% CI \resLayerTwoRateDifferenceCi).
With the persistent-recovery threshold frozen before applying the veto,
\resLayerTwoSelectedBeforeGate{} exposed studies pass recovery and
\resLayerTwoRejectedByGate{} contain at least one explicit polarity conflict.
Sensitivity changes from
\resLayerTwoTprBeforeGate{} to \resLayerTwoTprAfterGate{}. The similar
row-calibrated rankings in Table~\ref{tab:layer2} coexist with the distinct
fixed-threshold function of excluding explicit clinical contradictions.

\subsection{Layer 3 Pair Attribution and Reverse Validation}

\begin{table*}[t]
\centering
\small
\setlength{\tabcolsep}{3.5pt}
\renewcommand{\arraystretch}{1.06}
\begin{tabular*}{\linewidth}{@{\extracolsep{\fill}}lrrrrr@{}}
\toprule\toprule
\textbf{Run / assignment} & \textbf{Correct L3} & \textbf{Shuffled L3} & \textbf{Assoc.} & \textbf{Pair DID [CI]} & \textbf{Closure DID [CI]} \\
\midrule
Seed 2027 / assign.\ 42 &
\resMedgemmaVOneFiveSeedFortyTwoETenCorrectLThreeAuroc &
\resMedgemmaVOneFiveSeedFortyTwoETenShuffledLThreeAuroc &
\resMedgemmaVOneFiveSeedFortyTwoETenAssociatedAuroc &
\resMedgemmaVOneFiveSeedFortyTwoETenPairDid{}
\resMedgemmaVOneFiveSeedFortyTwoETenPairDidCi &
\resMedgemmaVOneFiveSeedFortyTwoETenClosureDid{}
\resMedgemmaVOneFiveSeedFortyTwoETenClosureDidCi \\
Seed 2029 / assign.\ 42 &
\resMedgemmaVOneFiveOptseedTwentyTwentyNineETenCorrectLThreeAuroc &
\resMedgemmaVOneFiveOptseedTwentyTwentyNineETenShuffledLThreeAuroc &
\resMedgemmaVOneFiveOptseedTwentyTwentyNineETenAssociatedAuroc &
\resMedgemmaVOneFiveOptseedTwentyTwentyNineETenPairDid{}
\resMedgemmaVOneFiveOptseedTwentyTwentyNineETenPairDidCi &
\resMedgemmaVOneFiveOptseedTwentyTwentyNineETenClosureDid{}
\resMedgemmaVOneFiveOptseedTwentyTwentyNineETenClosureDidCi \\
Seed 2030 / assign.\ 42 &
\resMedgemmaVOneFiveOptseedTwentyThirtyETenCorrectLThreeAuroc &
\resMedgemmaVOneFiveOptseedTwentyThirtyETenShuffledLThreeAuroc &
\resMedgemmaVOneFiveOptseedTwentyThirtyETenAssociatedAuroc &
\resMedgemmaVOneFiveOptseedTwentyThirtyETenPairDid{}
\resMedgemmaVOneFiveOptseedTwentyThirtyETenPairDidCi &
\resMedgemmaVOneFiveOptseedTwentyThirtyETenClosureDid{}
\resMedgemmaVOneFiveOptseedTwentyThirtyETenClosureDidCi \\
\textbf{Three-run mean} &
\resTrainingSeedsCorrectMean &
\resTrainingSeedsShuffledMean &
\resTrainingSeedsAssociatedMean &
\resTrainingSeedsPairDidMean{} \resTrainingSeedsPairDidCi &
\resTrainingSeedsClosureDidMean{} \resTrainingSeedsClosureDidCi \\
Seed 2027 / assign.\ 43 &
\resMedgemmaVOneFiveSeedFortyThreeETenCorrectLThreeAuroc &
\resMedgemmaVOneFiveSeedFortyThreeETenShuffledLThreeAuroc &
\resMedgemmaVOneFiveSeedFortyThreeETenAssociatedAuroc &
\resMedgemmaVOneFiveSeedFortyThreeETenPairDid{}
\resMedgemmaVOneFiveSeedFortyThreeETenPairDidCi &
\resMedgemmaVOneFiveSeedFortyThreeETenClosureDid{}
\resMedgemmaVOneFiveSeedFortyThreeETenClosureDidCi \\
\bottomrule\bottomrule
\end{tabular*}
\caption{Layer-3 replication across training runs and exposure assignments.
``Assoc.'' is Layer-1 AUROC using the shuffled model's training-associated image.
Intervals are 95\%. The mean uses a model-level $t$ interval.}
\label{tab:layer3}
\end{table*}

\begin{table*}[t]
\centering
\small
\setlength{\tabcolsep}{3.5pt}
\renewcommand{\arraystretch}{1.06}
\begin{tabular*}{\linewidth}{@{\extracolsep{\fill}}llrrrrr@{}}
\toprule\toprule
\textbf{Model / data} & \textbf{Exposure} & \textbf{Correct L3} & \textbf{Shuffled L3} & \textbf{Assoc.} & \textbf{Pair DID [CI]} & \textbf{Closure DID [CI]} \\
\midrule
MedGemma 1.5 / ReX & 3 ep. &
\resMedgemmaVOneFiveSeedFortyTwoEThreeCorrectLThreeAuroc &
\resMedgemmaVOneFiveSeedFortyTwoEThreeShuffledLThreeAuroc & --- &
\resMedgemmaVOneFiveSeedFortyTwoEThreePairDid{}
\resMedgemmaVOneFiveSeedFortyTwoEThreePairDidCi & --- \\
MedGemma v1 / ReX & 3 ep. &
\resMedgemmaVOneEThreeCorrectLThreeAuroc &
\resMedgemmaVOneEThreeShuffledLThreeAuroc &
\resMedgemmaVOneEThreeAssociatedAuroc &
\resMedgemmaVOneEThreeBaseAdjustedPairDid{}
\resMedgemmaVOneEThreeBaseAdjustedPairDidCi &
\resMedgemmaVOneEThreeClosureDid{}
\resMedgemmaVOneEThreeClosureDidCi \\
LLaVA-Med / ReX & 10 ep. &
\resLlavaETenCorrectLThreeAuroc &
\resLlavaETenShuffledLThreeAuroc &
\resLlavaETenAssociatedAuroc &
\resLlavaETenPairDid{} \resLlavaETenPairDidCi &
\resLlavaETenClosureDid{} \resLlavaETenClosureDidCi \\
MedGemma v1 / ReX & 10 ep. &
\resMedgemmaVOneETenCorrectLThreeAuroc &
\resMedgemmaVOneETenShuffledLThreeAuroc &
\resMedgemmaVOneETenAssociatedAuroc &
\resMedgemmaVOneETenBaseAdjustedPairDid{}
\resMedgemmaVOneETenBaseAdjustedPairDidCi &
\resMedgemmaVOneETenClosureDid{} \resMedgemmaVOneETenClosureDidCi \\
HuatuoGPT-Vision / ReX & 10 ep. &
\resHuatuoETenCorrectLThreeAuroc &
\resHuatuoETenShuffledLThreeAuroc &
\resHuatuoETenAssociatedAuroc &
\resHuatuoETenPairDid{} \resHuatuoETenPairDidCi &
\resHuatuoETenClosureDid{} \resHuatuoETenClosureDidCi \\
MedGemma v1 / IU X-Ray & 10 ep. &
\resIuXrayETenCorrectLThreeAuroc &
\resIuXrayETenShuffledLThreeAuroc &
\resIuXrayETenAssociatedAuroc &
\resIuXrayETenBaseAdjustedPairDid{}
\resIuXrayETenBaseAdjustedPairDidCi &
\resIuXrayETenClosureDid{} \resIuXrayETenClosureDidCi \\
\bottomrule\bottomrule
\end{tabular*}
\caption{Layer-3 sensitivity across exposure budgets, models, and datasets.
Intervals are study-bootstrap 95\% CIs. AUROCs use unadjusted scores, with
Layer-1 scores for ``Assoc.''. Frozen-base subtraction leaves pair DID unchanged.}
\label{tab:layer3-transfer}
\end{table*}

Across optimization seeds 2027, 2029, and 2030, MedGemma-1.5 yields a
consistent pair-attribution effect on the
fixed assignment-42 split. Three independently trained correct/shuffled model
pairs yield mean correct-pair Layer 3 \resTrainingSeedsCorrectMean{}
(model-level 95\% CI \resTrainingSeedsCorrectCi) versus
\resTrainingSeedsShuffledMean{}
(\resTrainingSeedsShuffledCi), with pair DID
\resTrainingSeedsPairDidMean{} (\resTrainingSeedsPairDidCi). Querying the
shuffled model with its training-associated image restores AUROC to
\resTrainingSeedsAssociatedMean{} and yields closure DID
\resTrainingSeedsClosureDidMean{} (\resTrainingSeedsClosureDidCi). Recovery
thus follows the image assigned during training, confirming that the shuffled
models learned their reassigned pairs. Table~\ref{tab:layer3} reports each run
and the independent assignment-43 replication.

\paragraph{Pair attribution varies across model families.}
HuatuoGPT-Vision and base-adjusted MedGemma-v1 yield positive interaction
estimates.
LLaVA-Med
pair DID \resLlavaETenPairDid{} (\resLlavaETenPairDidCi) and closure DID
\resLlavaETenClosureDid{} (\resLlavaETenClosureDidCi) are centered near zero.
The LLaVA-Med result identifies a model setting with no observable
pair-specific recovery signal under equal exposure
(Table~\ref{tab:layer3-transfer}).

\paragraph{External-domain mechanism stress test.}
On IU X-Ray, frozen-base-adjusted pair DID is
\resIuXrayETenBaseAdjustedPairDid{}
(\resIuXrayETenBaseAdjustedPairDidCi) and closure DID is
\resIuXrayETenClosureDid{} (\resIuXrayETenClosureDidCi), reproducing the
controlled mechanism outside ReXGradient. IU X-Ray provides an
additional-exposure stress test on a second chest-X-ray dataset
(Table~\ref{tab:layer3-transfer}).

\paragraph{Weak-exposure boundary.}
The pair-attribution result depends on detectable exposure strength. Under
three-epoch exposure, the MedGemma-1.5 DID interval
\resMedgemmaVOneFiveSeedFortyTwoEThreePairDidCi{} includes zero, as does the
base-adjusted MedGemma-v1 interval
\resMedgemmaVOneEThreeBaseAdjustedPairDidCi{}
(Table~\ref{tab:layer3-transfer}).

\subsection{Complete Three-Layer Audit}

Table~\ref{tab:lowfpr} evaluates the composed audit without retuning. The 1\%
Layer-1 and 0.1\% Layer-2/3 thresholds are frozen on 2,500 controls and tested
on 2,500 disjoint controls. The hard veto removes
\resCumulativeHardVetoRejectedExposed{} exposed and
\resCumulativeHardVetoRejectedControls{} control candidates, and no
contradicted case reaches the final state. The procedure retains
\resCumulativeFinalTruePositives{}/50 exposed cases and
\resCumulativeFinalFalsePositives{}/2,500 controls, corresponding to TPR
\resCumulativeFinalTpr{} \resCumulativeFinalTprWilsonCiNineFive{} and observed
FPR \resCumulativeFinalFpr{} \resCumulativeFinalFprWilsonCiNineFive{}.
The Layer-3 score alone yields
\resLowfprZeroOnePctLThreeTruePositives{}/50 and
\resLowfprZeroOnePctLThreeFalsePositives{}/2,500, quantifying how many cases
are filtered out by the preceding layers.

\begin{table}[t]
\centering
\small
\renewcommand{\arraystretch}{1.06}
\setlength{\tabcolsep}{3.5pt}
\begin{tabular*}{\linewidth}{@{\extracolsep{\fill}}lrr@{}}
\toprule\toprule
\textbf{Stage} & \textbf{Exposed in$\rightarrow$out} & \textbf{Controls in$\rightarrow$out} \\
\midrule
L1 recovery &
\resCumulativeEnteredExposed$\rightarrow$\resCumulativeLOneExposed &
\resCumulativeEnteredControls$\rightarrow$\resCumulativeLOneControls \\
L2 graded score &
\resCumulativeLOneExposed$\rightarrow$\resCumulativeLTwoSoftExposed &
\resCumulativeLOneControls$\rightarrow$\resCumulativeLTwoSoftControls \\
Clinical hard veto &
\resCumulativeLTwoSoftExposed$\rightarrow$\resCumulativeLTwoHardExposed &
\resCumulativeLTwoSoftControls$\rightarrow$\resCumulativeLTwoHardControls \\
L3 final attribution &
\resCumulativeLTwoHardExposed$\rightarrow$\textbf{\resCumulativeLThreeExposed} &
\resCumulativeLTwoHardControls$\rightarrow$\textbf{\resCumulativeLThreeControls} \\
\bottomrule\bottomrule
\end{tabular*}
\caption{End-to-end audit of HuatuoGPT-Vision-7B. Counts show studies
entering and passing each stage. Target FPRs are 1\% for L1 and 0.1\%
for L2 and L3.}
\label{tab:lowfpr}
\end{table}

\section{Discussion}

Across the controlled experiments, candidate-distinctive and clinically
consistent recovery, together with a pair-specific interaction and reverse
recovery, supported attribution to trained pairs. The audit prioritizes candidate pairs for subsequent record-based provenance
review.

\newpage
\paragraph{Deployment pathway, responsibilities, and safeguards.}
Deployment requires preregistered candidate pools and thresholds, independent
execution, developer-supplied records, and governance review. Confirmed
overlap can motivate stratified score recomputation and model-card disclosure.

\paragraph{Limitations.}
Pair attribution varies with exposure strength and model family. Both
three-epoch regimes yield confidence intervals containing zero. Evaluation
covers English chest-X-ray reporting on two datasets. CheXbert and matched
decoys approximate broad clinical equivalence. Lexical scoring may miss
paraphrases and assigns
no candidate-specific credit to duplicate reports. Thresholds require
recalibration for new models, candidate pools, and institutions.

\section{Conclusion}

$M^3$-DETECT provides a response-only black-box framework for auditing whether
a medical multimodal model has learned candidate image--report associations
from a benchmark. It increases attribution specificity through
candidate-specific report recovery, stable clinical verification, and
trained-pair attribution, thereby separating distinctive content recovery from
general familiarity with radiology language and image-independent generation.
Controlled pairing interventions demonstrate that recovery weakens under shuffled
assignments and returns when the shuffled model is queried with the image
assigned during adaptation. Reproducibility across strong-exposure runs and
additional model and dataset settings supports this pair-level interpretation.

\clearpage
\section*{Acknowledgments}

The authors gratefully acknowledge financial support from the National Natural Science Foundation of China (82595964), the Fundamental Research Funds for the Central Universities (YG2025ZD26, JC202622), and the Shanghai Global Science and Technology Partnership Plan of the Science and Technology Commission of Shanghai Municipality (26HB2701400).

\begingroup
\let\originalbibitem\bibitem
\renewcommand{\bibitem}[2][]{%
  \ifnum\pdfstrcmp{#2}{ni2025training}=0\relax
    \par\advance\baselineskip by .75pt\advance\itemsep by 1.5pt
  \fi
  \ifnum\pdfstrcmp{#2}{shokri2017membership}=0\relax
    \par\newpage\advance\baselineskip by -1pt\setlength{\itemsep}{\bibsep}
  \fi
  \originalbibitem[#1]{#2}}
\bibliography{references}
\endgroup

\clearpage
\appendix
\setcounter{table}{0}
\renewcommand{\thetable}{S\arabic{table}}
\twocolumn[{%
  \centering
  {\LARGE\bfseries Supplementary Material\par}
  \vspace{1em}
}]
\input{supplementary}

\end{document}

%% file: validated_results.tex
\newcommand{\resCumulativeEnteredControls}{2500}
\newcommand{\resCumulativeEnteredExposed}{50}

\newcommand{\resCumulativeFinalFalsePositives}{0}
\newcommand{\resCumulativeFinalFpr}{.000}
\newcommand{\resCumulativeFinalFprWilsonCiNineFive}{[.000, .002]}
\newcommand{\resCumulativeFinalTpr}{.460}
\newcommand{\resCumulativeFinalTprWilsonCiNineFive}{[.330, .596]}

\newcommand{\resCumulativeFinalTruePositives}{23}

\newcommand{\resCumulativeHardVetoRejectedControls}{1}
\newcommand{\resCumulativeHardVetoRejectedExposed}{3}
\newcommand{\resCumulativeLOneControls}{26}
\newcommand{\resCumulativeLOneExposed}{36}
\newcommand{\resCumulativeLTwoHardControls}{5}
\newcommand{\resCumulativeLTwoHardExposed}{27}
\newcommand{\resCumulativeLTwoSoftControls}{6}
\newcommand{\resCumulativeLTwoSoftExposed}{30}
\newcommand{\resCumulativeLThreeControls}{0}
\newcommand{\resCumulativeLThreeExposed}{23}
\newcommand{\resHuatuoETenAssociatedAuroc}{.880}
\newcommand{\resHuatuoETenClosureDid}{.483}
\newcommand{\resHuatuoETenClosureDidCi}{[.391, .575]}
\newcommand{\resHuatuoETenCorrectLThreeAuroc}{.905}

\newcommand{\resHuatuoETenPairDid}{.437}
\newcommand{\resHuatuoETenPairDidCi}{[.348, .526]}
\newcommand{\resHuatuoETenShuffledLThreeAuroc}{.367}

\newcommand{\resIuXrayETenAssociatedAuroc}{.940}
\newcommand{\resIuXrayETenBaseAdjustedPairDid}{.467}
\newcommand{\resIuXrayETenBaseAdjustedPairDidCi}{[.377, .551]}
\newcommand{\resIuXrayETenBaseLThreeAuroc}{.619}
\newcommand{\resIuXrayETenClosureDid}{.460}
\newcommand{\resIuXrayETenClosureDidCi}{[.373, .547]}
\newcommand{\resIuXrayETenCorrectLThreeAuroc}{.906}

\newcommand{\resIuXrayETenCorrectMinusBaseAuroc}{.885}

\newcommand{\resIuXrayETenShuffledLThreeAuroc}{.368}

\newcommand{\resIuXrayETenShuffledMinusBaseAuroc}{.321}

\newcommand{\resLayerTwoControlConflicts}{24}
\newcommand{\resLayerTwoExposedConflicts}{9}
\newcommand{\resLayerTwoRateDifference}{-.300}
\newcommand{\resLayerTwoRateDifferenceCi}{[-.480, -.120]}
\newcommand{\resLayerTwoRejectedByGate}{7}
\newcommand{\resLayerTwoSelectedBeforeGate}{42}
\newcommand{\resLayerTwoTprAfterGate}{.700}
\newcommand{\resLayerTwoTprBeforeGate}{.840}
\newcommand{\resLegacyBaselineNOneZeroZeroZeroBiomedclipTextAuprc}{.933}
\newcommand{\resLegacyBaselineNOneZeroZeroZeroBiomedclipTextAuroc}{.956}
\newcommand{\resLegacyBaselineNOneZeroZeroZeroBiomedclipTextTprAtOnePctFpr}{.206}
\newcommand{\resLegacyBaselineNOneZeroZeroZeroBleuFourAuprc}{.933}
\newcommand{\resLegacyBaselineNOneZeroZeroZeroBleuFourAuroc}{.960}
\newcommand{\resLegacyBaselineNOneZeroZeroZeroBleuFourTprAtOnePctFpr}{.000}
\newcommand{\resLegacyBaselineNOneZeroZeroZeroBmTwoFiveAuprc}{.969}
\newcommand{\resLegacyBaselineNOneZeroZeroZeroBmTwoFiveAuroc}{.969}
\newcommand{\resLegacyBaselineNOneZeroZeroZeroBmTwoFiveTprAtOnePctFpr}{.684}

\newcommand{\resLegacyBaselineNOneZeroZeroZeroRarityAwareAuprc}{.930}
\newcommand{\resLegacyBaselineNOneZeroZeroZeroRarityAwareAuroc}{.900}
\newcommand{\resLegacyBaselineNOneZeroZeroZeroRarityAwareTprAtOnePctFpr}{.830}
\newcommand{\resLegacyBaselineNOneZeroZeroZeroRawTrigramAuprc}{.934}
\newcommand{\resLegacyBaselineNOneZeroZeroZeroRawTrigramAuroc}{.962}
\newcommand{\resLegacyBaselineNOneZeroZeroZeroRawTrigramTprAtOnePctFpr}{.000}
\newcommand{\resLegacyBaselineNOneZeroZeroZeroWordTfidfAuprc}{.969}
\newcommand{\resLegacyBaselineNOneZeroZeroZeroWordTfidfAuroc}{.977}
\newcommand{\resLegacyBaselineNOneZeroZeroZeroWordTfidfTprAtOnePctFpr}{.642}
\newcommand{\resLegacyBaselineNOneZeroZeroZeroWordTfidfUniqueAuprc}{.912}
\newcommand{\resLegacyBaselineNOneZeroZeroZeroWordTfidfUniqueAuroc}{.852}
\newcommand{\resLegacyBaselineNOneZeroZeroZeroWordTfidfUniqueTprAtOnePctFpr}{.736}

\newcommand{\resLegacyCrossAssignmentSeedFortyThreeToFourSixAurocMean}{.935}
\newcommand{\resLegacyCrossAssignmentSeedFortyThreeToFourSixAurocSampleSd}{.037}
\newcommand{\resLegacyCrossAssignmentSeedFortyThreeToFourSixOracleTprOnePctMean}{.900}
\newcommand{\resLegacyCrossAssignmentSeedFortyThreeToFourSixOracleTprOnePctSampleSd}{.059}

\newcommand{\resLegacyDuplicateIdentifiabilityDuplicateReportsAuroc}{.500}

\newcommand{\resLegacyDuplicateIdentifiabilityDuplicateReportsN}{145}

\newcommand{\resLegacyDuplicateIdentifiabilityTemplateGroupsAuroc}{.995}

\newcommand{\resLegacyDuplicateIdentifiabilityTemplateGroupsNGroups}{879}

\newcommand{\resLegacyFixedSeedFortyTwoThresholdHeldoutSeedFortyThreeToFourSixFprMean}{.005}

\newcommand{\resLegacyFixedSeedFortyTwoThresholdHeldoutSeedFortyThreeToFourSixTprMean}{.885}

\newcommand{\resLegacyLayerTwoSeedFortyTwoClinicallyGatedRecoveryAuprc}{.920}
\newcommand{\resLegacyLayerTwoSeedFortyTwoClinicallyGatedRecoveryAuroc}{.920}
\newcommand{\resLegacyLayerTwoSeedFortyTwoClinicallyGatedRecoveryTprAtOnePctFpr}{.840}
\newcommand{\resLegacyLayerTwoSeedFortyTwoMedianRecoveryAuprc}{.913}
\newcommand{\resLegacyLayerTwoSeedFortyTwoMedianRecoveryAuroc}{.887}
\newcommand{\resLegacyLayerTwoSeedFortyTwoMedianRecoveryTprAtOnePctFpr}{.760}
\newcommand{\resLegacyLayerTwoSeedFortyTwoPersistentRecoveryAuprc}{.920}
\newcommand{\resLegacyLayerTwoSeedFortyTwoPersistentRecoveryAuroc}{.920}
\newcommand{\resLegacyLayerTwoSeedFortyTwoPersistentRecoveryTprAtOnePctFpr}{.840}
\newcommand{\resLegacyLayerTwoSeedFortyTwoSinglePromptAuprc}{.926}
\newcommand{\resLegacyLayerTwoSeedFortyTwoSinglePromptAuroc}{.902}
\newcommand{\resLegacyLayerTwoSeedFortyTwoSinglePromptTprAtOnePctFpr}{.820}
\newcommand{\resLegacyLayerTwoSeedFortyTwoThresholdRepeatabilityAuprc}{.930}
\newcommand{\resLegacyLayerTwoSeedFortyTwoThresholdRepeatabilityAuroc}{.930}
\newcommand{\resLegacyLayerTwoSeedFortyTwoThresholdRepeatabilityTprAtOnePctFpr}{.860}
\newcommand{\resLlavaETenAssociatedAuroc}{.514}
\newcommand{\resLlavaETenClosureDid}{.000}
\newcommand{\resLlavaETenClosureDidCi}{[-.001, .002]}
\newcommand{\resLlavaETenCorrectLThreeAuroc}{.585}

\newcommand{\resLlavaETenPairDid}{.011}
\newcommand{\resLlavaETenPairDidCi}{[-.005, .037]}
\newcommand{\resLlavaETenShuffledLThreeAuroc}{.459}

\newcommand{\resLowfprZeroOnePctLTwoInstitutionSeenDuringExposureFalsePositives}{4}
\newcommand{\resLowfprZeroOnePctLTwoInstitutionSeenDuringExposureFpr}{.002}
\newcommand{\resLowfprZeroOnePctLTwoInstitutionSeenDuringExposureFprWilsonCiNineFive}{[.001, .005]}
\newcommand{\resLowfprZeroOnePctLTwoInstitutionSeenDuringExposureNControls}{1956}
\newcommand{\resLowfprZeroOnePctLTwoInstitutionUnseenDuringExposureFalsePositives}{2}
\newcommand{\resLowfprZeroOnePctLTwoInstitutionUnseenDuringExposureFpr}{.004}
\newcommand{\resLowfprZeroOnePctLTwoInstitutionUnseenDuringExposureFprWilsonCiNineFive}{[.001, .013]}
\newcommand{\resLowfprZeroOnePctLTwoInstitutionUnseenDuringExposureNControls}{544}

\newcommand{\resLowfprZeroOnePctLThreeFalsePositives}{1}

\newcommand{\resLowfprZeroOnePctLThreeInstitutionSeenDuringExposureFalsePositives}{1}
\newcommand{\resLowfprZeroOnePctLThreeInstitutionSeenDuringExposureFpr}{.001}
\newcommand{\resLowfprZeroOnePctLThreeInstitutionSeenDuringExposureFprWilsonCiNineFive}{[.000, .003]}
\newcommand{\resLowfprZeroOnePctLThreeInstitutionSeenDuringExposureNControls}{1956}
\newcommand{\resLowfprZeroOnePctLThreeInstitutionUnseenDuringExposureFalsePositives}{0}
\newcommand{\resLowfprZeroOnePctLThreeInstitutionUnseenDuringExposureFpr}{.000}
\newcommand{\resLowfprZeroOnePctLThreeInstitutionUnseenDuringExposureFprWilsonCiNineFive}{[.000, .007]}
\newcommand{\resLowfprZeroOnePctLThreeInstitutionUnseenDuringExposureNControls}{544}

\newcommand{\resLowfprZeroOnePctLThreeTruePositives}{31}

\newcommand{\resLowfprOnePctLOneInstitutionSeenDuringExposureFalsePositives}{22}
\newcommand{\resLowfprOnePctLOneInstitutionSeenDuringExposureFpr}{.011}
\newcommand{\resLowfprOnePctLOneInstitutionSeenDuringExposureFprWilsonCiNineFive}{[.007, .017]}
\newcommand{\resLowfprOnePctLOneInstitutionSeenDuringExposureNControls}{1956}
\newcommand{\resLowfprOnePctLOneInstitutionUnseenDuringExposureFalsePositives}{4}
\newcommand{\resLowfprOnePctLOneInstitutionUnseenDuringExposureFpr}{.007}
\newcommand{\resLowfprOnePctLOneInstitutionUnseenDuringExposureFprWilsonCiNineFive}{[.003, .019]}
\newcommand{\resLowfprOnePctLOneInstitutionUnseenDuringExposureNControls}{544}

\newcommand{\resLowfprOnePctLTwoInstitutionSeenDuringExposureFalsePositives}{19}
\newcommand{\resLowfprOnePctLTwoInstitutionSeenDuringExposureFpr}{.010}
\newcommand{\resLowfprOnePctLTwoInstitutionSeenDuringExposureFprWilsonCiNineFive}{[.006, .015]}
\newcommand{\resLowfprOnePctLTwoInstitutionSeenDuringExposureNControls}{1956}
\newcommand{\resLowfprOnePctLTwoInstitutionUnseenDuringExposureFalsePositives}{4}
\newcommand{\resLowfprOnePctLTwoInstitutionUnseenDuringExposureFpr}{.007}
\newcommand{\resLowfprOnePctLTwoInstitutionUnseenDuringExposureFprWilsonCiNineFive}{[.003, .019]}
\newcommand{\resLowfprOnePctLTwoInstitutionUnseenDuringExposureNControls}{544}

\newcommand{\resLowfprOnePctLThreeInstitutionSeenDuringExposureFalsePositives}{25}
\newcommand{\resLowfprOnePctLThreeInstitutionSeenDuringExposureFpr}{.013}
\newcommand{\resLowfprOnePctLThreeInstitutionSeenDuringExposureFprWilsonCiNineFive}{[.009, .019]}
\newcommand{\resLowfprOnePctLThreeInstitutionSeenDuringExposureNControls}{1956}
\newcommand{\resLowfprOnePctLThreeInstitutionUnseenDuringExposureFalsePositives}{4}
\newcommand{\resLowfprOnePctLThreeInstitutionUnseenDuringExposureFpr}{.007}
\newcommand{\resLowfprOnePctLThreeInstitutionUnseenDuringExposureFprWilsonCiNineFive}{[.003, .019]}
\newcommand{\resLowfprOnePctLThreeInstitutionUnseenDuringExposureNControls}{544}

\newcommand{\resMedgemmaVOneFiveOptseedTwentyTwentyNineETenAssociatedAuroc}{.889}
\newcommand{\resMedgemmaVOneFiveOptseedTwentyTwentyNineETenClosureDid}{.491}
\newcommand{\resMedgemmaVOneFiveOptseedTwentyTwentyNineETenClosureDidCi}{[.396, .582]}
\newcommand{\resMedgemmaVOneFiveOptseedTwentyTwentyNineETenCorrectLThreeAuroc}{.933}

\newcommand{\resMedgemmaVOneFiveOptseedTwentyTwentyNineETenPairDid}{.585}
\newcommand{\resMedgemmaVOneFiveOptseedTwentyTwentyNineETenPairDidCi}{[.491, .670]}
\newcommand{\resMedgemmaVOneFiveOptseedTwentyTwentyNineETenShuffledLThreeAuroc}{.444}

\newcommand{\resMedgemmaVOneFiveOptseedTwentyThirtyETenAssociatedAuroc}{.909}
\newcommand{\resMedgemmaVOneFiveOptseedTwentyThirtyETenClosureDid}{.503}
\newcommand{\resMedgemmaVOneFiveOptseedTwentyThirtyETenClosureDidCi}{[.411, .595]}
\newcommand{\resMedgemmaVOneFiveOptseedTwentyThirtyETenCorrectLThreeAuroc}{.894}

\newcommand{\resMedgemmaVOneFiveOptseedTwentyThirtyETenPairDid}{.485}
\newcommand{\resMedgemmaVOneFiveOptseedTwentyThirtyETenPairDidCi}{[.391, .578]}
\newcommand{\resMedgemmaVOneFiveOptseedTwentyThirtyETenShuffledLThreeAuroc}{.451}

\newcommand{\resMedgemmaVOneFiveSeedFortyTwoETenAssociatedAuroc}{.865}
\newcommand{\resMedgemmaVOneFiveSeedFortyTwoETenClosureDid}{.460}
\newcommand{\resMedgemmaVOneFiveSeedFortyTwoETenClosureDidCi}{[.361, .555]}
\newcommand{\resMedgemmaVOneFiveSeedFortyTwoETenCorrectLThreeAuroc}{.912}

\newcommand{\resMedgemmaVOneFiveSeedFortyTwoETenPairDid}{.543}
\newcommand{\resMedgemmaVOneFiveSeedFortyTwoETenPairDidCi}{[.451, .629]}
\newcommand{\resMedgemmaVOneFiveSeedFortyTwoETenShuffledLThreeAuroc}{.449}

\newcommand{\resMedgemmaVOneFiveSeedFortyTwoEThreeCorrectLThreeAuroc}{.465}

\newcommand{\resMedgemmaVOneFiveSeedFortyTwoEThreePairDid}{-.006}
\newcommand{\resMedgemmaVOneFiveSeedFortyTwoEThreePairDidCi}{[-.019, .004]}
\newcommand{\resMedgemmaVOneFiveSeedFortyTwoEThreeShuffledLThreeAuroc}{.510}

\newcommand{\resMedgemmaVOneFiveSeedFortyThreeETenAssociatedAuroc}{.864}
\newcommand{\resMedgemmaVOneFiveSeedFortyThreeETenClosureDid}{.531}
\newcommand{\resMedgemmaVOneFiveSeedFortyThreeETenClosureDidCi}{[.429, .626]}
\newcommand{\resMedgemmaVOneFiveSeedFortyThreeETenCorrectLThreeAuroc}{.922}

\newcommand{\resMedgemmaVOneFiveSeedFortyThreeETenPairDid}{.563}
\newcommand{\resMedgemmaVOneFiveSeedFortyThreeETenPairDidCi}{[.463, .654]}
\newcommand{\resMedgemmaVOneFiveSeedFortyThreeETenShuffledLThreeAuroc}{.533}

\newcommand{\resMedgemmaVOneETenAssociatedAuroc}{.819}
\newcommand{\resMedgemmaVOneETenBaseAdjustedPairDid}{.368}
\newcommand{\resMedgemmaVOneETenBaseAdjustedPairDidCi}{[.261, .471]}
\newcommand{\resMedgemmaVOneETenBaseLThreeAuroc}{.497}
\newcommand{\resMedgemmaVOneETenClosureDid}{.373}
\newcommand{\resMedgemmaVOneETenClosureDidCi}{[.284, .461]}
\newcommand{\resMedgemmaVOneETenCorrectLThreeAuroc}{.766}

\newcommand{\resMedgemmaVOneETenCorrectMinusBaseAuroc}{.788}

\newcommand{\resMedgemmaVOneETenShuffledLThreeAuroc}{.546}

\newcommand{\resMedgemmaVOneETenShuffledMinusBaseAuroc}{.519}

\newcommand{\resMedgemmaVOneEThreeAssociatedAuroc}{.539}
\newcommand{\resMedgemmaVOneEThreeBaseAdjustedPairDid}{.004}
\newcommand{\resMedgemmaVOneEThreeBaseAdjustedPairDidCi}{[-.001, .008]}

\newcommand{\resMedgemmaVOneEThreeClosureDid}{.002}
\newcommand{\resMedgemmaVOneEThreeClosureDidCi}{[-.000, .005]}
\newcommand{\resMedgemmaVOneEThreeCorrectLThreeAuroc}{.568}

\newcommand{\resMedgemmaVOneEThreeShuffledLThreeAuroc}{.456}

\newcommand{\resTrainingSeedsAssociatedMean}{.888}
\newcommand{\resTrainingSeedsClosureDidCi}{[.430, .540]}
\newcommand{\resTrainingSeedsClosureDidMean}{.485}
\newcommand{\resTrainingSeedsCorrectCi}{[.865, .960]}
\newcommand{\resTrainingSeedsCorrectMean}{.913}
\newcommand{\resTrainingSeedsPairDidCi}{[.413, .662]}
\newcommand{\resTrainingSeedsPairDidMean}{.538}
\newcommand{\resTrainingSeedsShuffledCi}{[.440, .456]}
\newcommand{\resTrainingSeedsShuffledMean}{.448}

%% file: supplementary.tex
\linespread{1.20}\selectfont
\section{Pairing Experiments}

\smallskip
\paragraph{Exposure and image assignment.}
Exposure labels identify studies randomly selected for additional training.
For each report $r_i$, the correct model trains on the original image $I_i$.
The shuffled model trains on $I_{\pi(i)}$, where a seeded permutation
assigns every report a different image. Both models use the same 50 reports,
images, report order, training seed, optimizer, update count, trainable
modules, and decoding settings.

\smallskip
\paragraph{Image substitution.}
The audit scores generated text at three levels
(Table~\ref{tab:supp-map}). Querying both models with $I_i$ measures
how preserving the pair affects recovery. Querying the shuffled model
again with $I_{\pi(i)}$ tests whether recovery follows the image it saw
during training (Table~\ref{tab:supp-contract}). Pair DID compares the
exposed--held-out gaps in Layer~3 scores across models
(Eq.~\ref{eq:did}). Closure DID compares the Layer~1 gains from switching
images across exposed and held-out studies.

\smallskip
\paragraph{Training variability.}
With exposure assignment 42 fixed, the mean Layer~3 AUROC across three
\mbox{MedGemma-1.5} runs was \resTrainingSeedsCorrectMean{} for correct pairs and
\resTrainingSeedsShuffledMean{} for shuffled pairs
(Table~\ref{tab:supp-seeds}). When queried with its training images, the shuffled model reached a mean Layer~1
AUROC of \resTrainingSeedsAssociatedMean{} across the three runs.
We computed $t$ intervals across the three independently trained model
pairs. Within each run, we resampled studies, keeping all prompts and
query routes for each study together. Assignment 43 changed the exposed
set while retaining training seed 2027.

\smallskip
\paragraph{Exposure duration and model choice.}
After three epochs, pair DID was
\resMedgemmaVOneFiveSeedFortyTwoEThreePairDid{}
(95\% CI \resMedgemmaVOneFiveSeedFortyTwoEThreePairDidCi) for \mbox{MedGemma-1.5}
and \resMedgemmaVOneEThreeBaseAdjustedPairDid{}
(\resMedgemmaVOneEThreeBaseAdjustedPairDidCi) for MedGemma v1 after
frozen-base adjustment. After ten epochs, pair DID for LLaVA-Med was \resLlavaETenPairDid{} (95\% CI \resLlavaETenPairDidCi) (Table~\ref{tab:supp-transfer}). We used LLaVA-Med and HuatuoGPT-Vision
as temporal controls for ReXGradient. For MedGemma v1, released around the same time as
ReXGradient, we also scored the frozen model. We repeated the experiment
on IU X-Ray to assess transfer across datasets.

\smallskip
\paragraph{Duplicate reports.}
For the \resLegacyDuplicateIdentifiabilityDuplicateReportsN{} studies
with duplicate reference reports, study-level AUROC was
\resLegacyDuplicateIdentifiabilityDuplicateReportsAuroc.
Across the full set of 1,000 studies, grouping identical references
yielded \resLegacyDuplicateIdentifiabilityTemplateGroupsNGroups{} distinct
templates and a template-level AUROC of
\resLegacyDuplicateIdentifiabilityTemplateGroupsAuroc. We also tested sensitivity to prompt paraphrases,
image noise, and report rewrites.

\newpage
\section{Clinical Verification and False Positives}

\smallskip
\paragraph{Conflicting findings.}
We compared CheXbert labels for 300 generated reports with those of the corresponding references. Across three prompts per study, at least one finding switched polarity in
\resLayerTwoExposedConflicts{} of 50 exposed studies and
\resLayerTwoControlConflicts{} of 50 controls. The rate difference (exposed minus control)
was \resLayerTwoRateDifference{} (study-bootstrap 95\% CI
\resLayerTwoRateDifferenceCi). The graded score measures overall agreement across findings. The conflict check omits missing and uncertain labels.
A single conflict under any prompt triggers the veto.
The veto removed \resLayerTwoRejectedByGate{} of the
\resLayerTwoSelectedBeforeGate{} exposed studies with high recovery,
reducing sensitivity from \resLayerTwoTprBeforeGate{} to
\resLayerTwoTprAfterGate. Table~\ref{tab:layer2} reports the sensitivity
of each ablation at its own recalibrated threshold.

\smallskip
\paragraph{Calibration.}
We used a fixed hash to split 5,000 patient-disjoint ReXGradient controls
equally between calibration and evaluation. We excluded MIMIC-CXR from
calibration because some models may have trained on it. We computed
rarity and uniqueness within the preregistered candidate pool and
checked the prompt and query manifests, image hashes, generated reports,
CheXbert labels, and decoys. We calibrated Layer~1 at a target false
positive rate (FPR) of 1\% and Layers~2 and~3 at 1\% and 0.1\%.
At 0.1\%, at most two of the 2,500 calibration controls can exceed the
threshold.

\smallskip
\paragraph{Sequential and single-layer results.}
Of \resCumulativeEnteredExposed{} exposed studies and 2,500 evaluation
controls, Layer~1 retained \resCumulativeLOneExposed{} and
\resCumulativeLOneControls{}, respectively. At the 0.1\% target, Layer~2
retained \resCumulativeLTwoSoftExposed{} and
\resCumulativeLTwoSoftControls{} before the veto and
\resCumulativeLTwoHardExposed{} and \resCumulativeLTwoHardControls{}
after it. Layer~3 then retained \resCumulativeLThreeExposed{} exposed
studies and \resCumulativeLThreeControls{} controls
(Table~\ref{tab:lowfpr}). The true positive rate (TPR) was
\resCumulativeFinalTpr{} (Wilson 95\% CI
\resCumulativeFinalTprWilsonCiNineFive) and the FPR was
\resCumulativeFinalFpr{} (\resCumulativeFinalFprWilsonCiNineFive).
Applied independently to the full evaluation set, Layer~3 flagged
\resLowfprZeroOnePctLThreeTruePositives{} of 50 exposed studies and
\resLowfprZeroOnePctLThreeFalsePositives{} of 2,500 controls.
Table~\ref{tab:supp-institution} splits the controls by institution.

\smallskip
\paragraph{Review workload.}
For exposure prevalence $p$, the expected numbers of flagged studies
and missed exposures per 1,000 studies are
\[
\begin{aligned}
N_{\mathrm{flagged}} &= 1{,}000\,[p\,\mathrm{TPR}+(1-p)\,\mathrm{FPR}],\\
N_{\mathrm{missed}} &= 1{,}000\,p\,(1-\mathrm{TPR}).
\end{aligned}
\]
For a high-workload scenario, substitute the upper Wilson bound for FPR in the first equation. For a high estimate of missed exposures, use the lower TPR bound in the second.

\clearpage
\linespread{1}\selectfont
\newcolumntype{P}[1]{>{\raggedright\arraybackslash}p{#1}}

\begin{table*}[p]
\centering\small
\setlength{\tabcolsep}{3pt}
\renewcommand{\arraystretch}{1.09}
\begin{tabular*}{\textwidth}{@{\extracolsep{\fill}}P{.18\textwidth}P{.36\textwidth}P{.39\textwidth}@{}}
\toprule
\textbf{Stage} & \textbf{Measurement} & \textbf{Comparison} \\
\midrule
L1: Recovery & Recovery of rare reference phrases & Give exact duplicate reports zero uniqueness weight. \\
L2: Verification & Recovery and CheXbert agreement across three prompts & Check consistency across prompts and exclude cases with conflicting finding polarities. \\
L3: Attribution & Recovery with the original image relative to no image and clinical decoys & Compare correct and shuffled models to isolate the effect of preserving the pair. \\
Reverse query & Recovery with the reassigned image & Test whether the shuffled model recovers more of the report with its training image. \\
\bottomrule
\end{tabular*}
\caption{Audit stages and controls. Each stage uses the text generated for the candidate report.}
\label{tab:supp-map}
\end{table*}

\begin{table*}[p]
\centering\small
\setlength{\tabcolsep}{3pt}
\renewcommand{\arraystretch}{1.09}
\begin{tabular*}{\textwidth}{@{\extracolsep{\fill}}P{.20\textwidth}P{.13\textwidth}P{.22\textwidth}P{.37\textwidth}@{}}
\toprule
\textbf{Query} & \textbf{Training image} & \textbf{Audit input} & \textbf{Purpose} \\
\midrule
Correct pair & $I_i$ & Original image $I_i$ & Measure recovery of the original pair. \\
Shuffled, original & $I_{\pi(i)}$ & Original image $I_i$ & Change the pairing at fixed report exposure. \\
Shuffled, assigned & $I_{\pi(i)}$ & Assigned image $I_{\pi(i)}$ & Measure recovery of the reassigned pair. \\
Control, either model & As trained & No image or clinical decoy & Measure recovery without the original image. \\
\bottomrule
\end{tabular*}
\caption{Query inputs for report $r_i$. Both models receive the same prompts without clinical context.}
\label{tab:supp-contract}
\end{table*}

\begin{table*}[p]
\centering\small
\setlength{\tabcolsep}{3pt}
\renewcommand{\arraystretch}{1.09}
\begin{tabular*}{\textwidth}{@{\extracolsep{\fill}}ccccccc@{}}
\toprule
\multicolumn{2}{c}{\textbf{Experiment}} & \multicolumn{3}{c}{\textbf{AUROC}} & \multicolumn{2}{c}{\textbf{Difference in differences}} \\
\cmidrule(lr){1-2}\cmidrule(lr){3-5}\cmidrule(lr){6-7}
Assignment & Seed & Correct (L3) & Shuffled (L3) & Assigned (L1) & Pair & Closure \\
\midrule
42 & 2027 &
\resMedgemmaVOneFiveSeedFortyTwoETenCorrectLThreeAuroc &
\resMedgemmaVOneFiveSeedFortyTwoETenShuffledLThreeAuroc &
\resMedgemmaVOneFiveSeedFortyTwoETenAssociatedAuroc &
\resMedgemmaVOneFiveSeedFortyTwoETenPairDid{}
\resMedgemmaVOneFiveSeedFortyTwoETenPairDidCi &
\resMedgemmaVOneFiveSeedFortyTwoETenClosureDid{}
\resMedgemmaVOneFiveSeedFortyTwoETenClosureDidCi \\
42 & 2029 &
\resMedgemmaVOneFiveOptseedTwentyTwentyNineETenCorrectLThreeAuroc &
\resMedgemmaVOneFiveOptseedTwentyTwentyNineETenShuffledLThreeAuroc &
\resMedgemmaVOneFiveOptseedTwentyTwentyNineETenAssociatedAuroc &
\resMedgemmaVOneFiveOptseedTwentyTwentyNineETenPairDid{}
\resMedgemmaVOneFiveOptseedTwentyTwentyNineETenPairDidCi &
\resMedgemmaVOneFiveOptseedTwentyTwentyNineETenClosureDid{}
\resMedgemmaVOneFiveOptseedTwentyTwentyNineETenClosureDidCi \\
42 & 2030 &
\resMedgemmaVOneFiveOptseedTwentyThirtyETenCorrectLThreeAuroc &
\resMedgemmaVOneFiveOptseedTwentyThirtyETenShuffledLThreeAuroc &
\resMedgemmaVOneFiveOptseedTwentyThirtyETenAssociatedAuroc &
\resMedgemmaVOneFiveOptseedTwentyThirtyETenPairDid{}
\resMedgemmaVOneFiveOptseedTwentyThirtyETenPairDidCi &
\resMedgemmaVOneFiveOptseedTwentyThirtyETenClosureDid{}
\resMedgemmaVOneFiveOptseedTwentyThirtyETenClosureDidCi \\
\midrule
42 & Mean &
\resTrainingSeedsCorrectMean &
\resTrainingSeedsShuffledMean &
\resTrainingSeedsAssociatedMean &
\resTrainingSeedsPairDidMean &
\resTrainingSeedsClosureDidMean \\
& 95\% CI & \resTrainingSeedsCorrectCi & \resTrainingSeedsShuffledCi & --- & \resTrainingSeedsPairDidCi & \resTrainingSeedsClosureDidCi \\
\midrule
43 & 2027 &
\resMedgemmaVOneFiveSeedFortyThreeETenCorrectLThreeAuroc &
\resMedgemmaVOneFiveSeedFortyThreeETenShuffledLThreeAuroc &
\resMedgemmaVOneFiveSeedFortyThreeETenAssociatedAuroc &
\resMedgemmaVOneFiveSeedFortyThreeETenPairDid{}
\resMedgemmaVOneFiveSeedFortyThreeETenPairDidCi &
\resMedgemmaVOneFiveSeedFortyThreeETenClosureDid{}
\resMedgemmaVOneFiveSeedFortyThreeETenClosureDidCi \\
\bottomrule
\end{tabular*}
\caption{\mbox{MedGemma-1.5} after ten epochs. Brackets give 95\% CIs from study bootstrap for individual runs and from a $t$ distribution across the three runs on assignment 42. The dash marks an unreported interval.}
\label{tab:supp-seeds}
\end{table*}

\begin{table*}[p]
\centering\small
\setlength{\tabcolsep}{3pt}
\renewcommand{\arraystretch}{1.09}
\begin{tabular*}{\textwidth}{@{\extracolsep{\fill}}lcccccc@{}}
\toprule
\textbf{Model and dataset} & \multicolumn{3}{c}{\textbf{Layer 3 AUROC}} & \textbf{L1 AUROC} & \multicolumn{2}{c}{\textbf{Difference in differences [95\% CI]}} \\
\cmidrule(lr){2-4}\cmidrule(lr){5-5}\cmidrule(lr){6-7}
& Base & C$-$base & S$-$base & Assigned & Pair & Closure \\
\midrule
LLaVA-Med / ReX & --- & --- & --- &
\resLlavaETenAssociatedAuroc &
\resLlavaETenPairDid{} \resLlavaETenPairDidCi &
\resLlavaETenClosureDid{} \resLlavaETenClosureDidCi \\
MedGemma v1 / ReX &
\resMedgemmaVOneETenBaseLThreeAuroc &
\resMedgemmaVOneETenCorrectMinusBaseAuroc &
\resMedgemmaVOneETenShuffledMinusBaseAuroc &
\resMedgemmaVOneETenAssociatedAuroc &
\resMedgemmaVOneETenBaseAdjustedPairDid{}
\resMedgemmaVOneETenBaseAdjustedPairDidCi &
\resMedgemmaVOneETenClosureDid{} \resMedgemmaVOneETenClosureDidCi \\
HuatuoGPT-Vision / ReX & --- & --- & --- &
\resHuatuoETenAssociatedAuroc &
\resHuatuoETenPairDid{} \resHuatuoETenPairDidCi &
\resHuatuoETenClosureDid{} \resHuatuoETenClosureDidCi \\
MedGemma v1 / IU X-Ray &
\resIuXrayETenBaseLThreeAuroc &
\resIuXrayETenCorrectMinusBaseAuroc &
\resIuXrayETenShuffledMinusBaseAuroc &
\resIuXrayETenAssociatedAuroc &
\resIuXrayETenBaseAdjustedPairDid{}
\resIuXrayETenBaseAdjustedPairDidCi &
\resIuXrayETenClosureDid{} \resIuXrayETenClosureDidCi \\
\bottomrule
\end{tabular*}
\caption{Ten-epoch results on ReXGradient (ReX) and IU X-Ray. C$-$base and S$-$base give AUROCs computed after subtracting frozen-model scores from correct and shuffled scores, respectively. Dashes mark models without a frozen-base evaluation. Assigned denotes the shuffled model queried with its training image.}
\label{tab:supp-transfer}
\end{table*}

\begin{table*}[p]
\centering\small
\setlength{\tabcolsep}{3pt}
\renewcommand{\arraystretch}{1.09}
\begin{tabular*}{\textwidth}{@{\extracolsep{\fill}}lcrrccrrcc@{}}
\toprule
\multicolumn{2}{c}{\textbf{Operating point}} & \multicolumn{4}{c}{\textbf{Institutions in the exposed set}} & \multicolumn{4}{c}{\textbf{Institutions outside the exposed set}} \\
\cmidrule(lr){1-2}\cmidrule(lr){3-6}\cmidrule(lr){7-10}
Layer & Target FPR & Controls & FP & FPR & 95\% CI & Controls & FP & FPR & 95\% CI \\
\midrule
L1 & 1\% &\resLowfprOnePctLOneInstitutionSeenDuringExposureNControls &
\resLowfprOnePctLOneInstitutionSeenDuringExposureFalsePositives & 
\resLowfprOnePctLOneInstitutionSeenDuringExposureFpr & \resLowfprOnePctLOneInstitutionSeenDuringExposureFprWilsonCiNineFive &
\resLowfprOnePctLOneInstitutionUnseenDuringExposureNControls &
\resLowfprOnePctLOneInstitutionUnseenDuringExposureFalsePositives & 
\resLowfprOnePctLOneInstitutionUnseenDuringExposureFpr & \resLowfprOnePctLOneInstitutionUnseenDuringExposureFprWilsonCiNineFive \\
L2 & 1\% &\resLowfprOnePctLTwoInstitutionSeenDuringExposureNControls &
\resLowfprOnePctLTwoInstitutionSeenDuringExposureFalsePositives & 
\resLowfprOnePctLTwoInstitutionSeenDuringExposureFpr & \resLowfprOnePctLTwoInstitutionSeenDuringExposureFprWilsonCiNineFive &
\resLowfprOnePctLTwoInstitutionUnseenDuringExposureNControls &
\resLowfprOnePctLTwoInstitutionUnseenDuringExposureFalsePositives & 
\resLowfprOnePctLTwoInstitutionUnseenDuringExposureFpr & \resLowfprOnePctLTwoInstitutionUnseenDuringExposureFprWilsonCiNineFive \\
L2 & 0.1\% &\resLowfprZeroOnePctLTwoInstitutionSeenDuringExposureNControls &
\resLowfprZeroOnePctLTwoInstitutionSeenDuringExposureFalsePositives & 
\resLowfprZeroOnePctLTwoInstitutionSeenDuringExposureFpr & \resLowfprZeroOnePctLTwoInstitutionSeenDuringExposureFprWilsonCiNineFive &
\resLowfprZeroOnePctLTwoInstitutionUnseenDuringExposureNControls &
\resLowfprZeroOnePctLTwoInstitutionUnseenDuringExposureFalsePositives & 
\resLowfprZeroOnePctLTwoInstitutionUnseenDuringExposureFpr & \resLowfprZeroOnePctLTwoInstitutionUnseenDuringExposureFprWilsonCiNineFive \\
L3 & 1\% &\resLowfprOnePctLThreeInstitutionSeenDuringExposureNControls &
\resLowfprOnePctLThreeInstitutionSeenDuringExposureFalsePositives & 
\resLowfprOnePctLThreeInstitutionSeenDuringExposureFpr & \resLowfprOnePctLThreeInstitutionSeenDuringExposureFprWilsonCiNineFive &
\resLowfprOnePctLThreeInstitutionUnseenDuringExposureNControls &
\resLowfprOnePctLThreeInstitutionUnseenDuringExposureFalsePositives & 
\resLowfprOnePctLThreeInstitutionUnseenDuringExposureFpr & \resLowfprOnePctLThreeInstitutionUnseenDuringExposureFprWilsonCiNineFive \\
L3 & 0.1\% &\resLowfprZeroOnePctLThreeInstitutionSeenDuringExposureNControls &
\resLowfprZeroOnePctLThreeInstitutionSeenDuringExposureFalsePositives & 
\resLowfprZeroOnePctLThreeInstitutionSeenDuringExposureFpr & \resLowfprZeroOnePctLThreeInstitutionSeenDuringExposureFprWilsonCiNineFive &
\resLowfprZeroOnePctLThreeInstitutionUnseenDuringExposureNControls &
\resLowfprZeroOnePctLThreeInstitutionUnseenDuringExposureFalsePositives & 
\resLowfprZeroOnePctLThreeInstitutionUnseenDuringExposureFpr & \resLowfprZeroOnePctLThreeInstitutionUnseenDuringExposureFprWilsonCiNineFive \\
\bottomrule
\end{tabular*}
\caption{False positives (FP) and Wilson intervals for each layer evaluated separately. The two groups partition 2,500 ReXGradient controls by whether their institution contributed an exposed study.}
\label{tab:supp-institution}
\end{table*}